\pdfoutput=1
\documentclass[conference]{IEEEtran}
\IEEEoverridecommandlockouts

\usepackage{cite}
\usepackage{amsmath,amssymb,amsfonts}
\usepackage{graphicx}
\usepackage{textcomp}
\usepackage{xcolor}
\usepackage{booktabs}
\usepackage{url}

\def\BibTeX{{\rm B\kern-.05em{\sc i\kern-.025em b}\kern-.08em
    T\kern-.1667em\lower.7ex\hbox{E}\kern-.125emX}}

\begin{document}

\title{From Words to Rows: Prompt-Conditioned Real-Time Semantic Mapping for Agricultural Robots}

\author{
\IEEEauthorblockN{Travimadox Webb}
\IEEEauthorblockA{\textit{Dept. of Electrical Engineering} \\
\textit{African Robotics Unit} \\
\textit{University of Cape Town} \\
Cape Town, South Africa \\
wbbtra001@myuct.ac.za}
\and
\IEEEauthorblockN{Paul Amayo}
\IEEEauthorblockA{\textit{Dept. of Electrical Engineering} \\
\textit{African Robotics Unit} \\
\textit{University of Cape Town} \\
Cape Town, South Africa \\
paul.amayo@uct.ac.za}
\and
\IEEEauthorblockN{Talifhani Nemaangani}
\IEEEauthorblockA{\textit{Dept. of Electrical Engineering} \\
\textit{Intelligent Connectivity Group} \\
\textit{University of Cape Town} \\
Cape Town, South Africa \\
nmntal002@myuct.ac.za}
\thanks{Code: \protect\url{https://github.com/Travimadox/SANA-map} \quad Project page: \protect\url{https://travimadox.github.io/sana-map-page/}}
}

\maketitle

\begin{figure*}[t]
    \centering
    \includegraphics[width=0.85\textwidth]{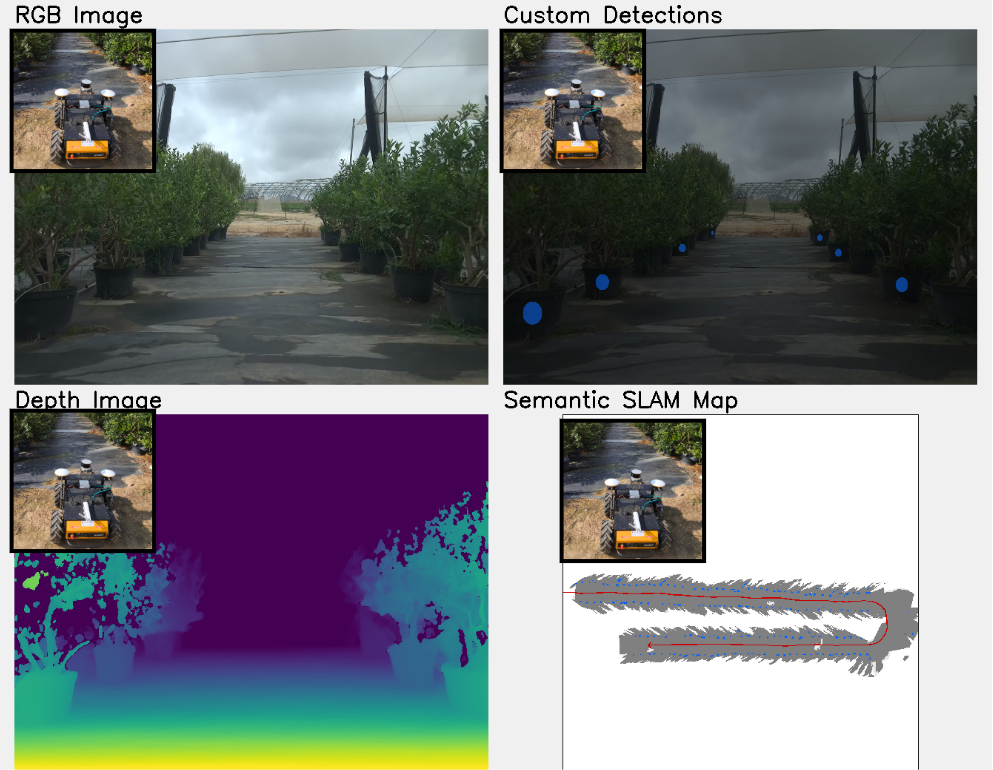}
    \caption{SANA-map running live at Greendale Berry Farm. Top: the RGB frame and the prompt-conditioned
    detections it produces on the visible plant containers. Bottom: the metric depth used for back-projection
    and the accumulated semantic BEV map, showing the driven trajectory (red) and the recovered row structure.
    All four panels are produced online by the deployed pipeline.}
    \label{fig:teaser}
\end{figure*}

\begin{abstract}
Plant-level agricultural tasks require maps that preserve crop geometry while remaining adaptable to changes in crop type, growth stage, and deployment objective. Conventional semantic mapping systems typically inherit a fixed detector vocabulary, while many open-vocabulary perception models remain too computationally expensive for continuous onboard use. This paper presents Semantic Agricultural Navigation Agent map (SANA-map), a real-time open-vocabulary semantic mapping system that constructs a multichannel bird's-eye-view (BEV) map from RGB-D observations, robot pose, and user-specified semantic categories. Open-vocabulary instance masks are fused with depth, back-projected into a semantic point cloud, voxelised, and collapsed into a metric BEV representation. We evaluate SANA-map on a controlled 20-plant indoor test bed and at Greendale Berry Farm in Klapmuts, South Africa. Onboard benchmarking shows that YOLOE reaches 30.3~fps, while proxy prompts recover a usable crop signal when direct crop prompts fail. The complete pipeline operates at 13.7~Hz indoors and 20.9~Hz outdoors; a controlled logging comparison shows that exporting the map every frame reduces throughput to 6.5~Hz, whereas exporting every 30th frame sustains 22.4~Hz. Conditioned on successful row recovery, SANA-map matches indoor inter-row spacing with 0.062~m mean absolute error (12 of 15 runs) and outdoor within-bed spacing with 0.134~m mean absolute error (3 of 5 traverses) on traversals with coherent pose estimates. Separate drift-degraded traversals show that odometry error propagates directly into global row distortion. These results demonstrate real-time, reconfigurable semantic mapping via visually grounded proxy prompting, without farm- or crop-specific detector retraining.
\end{abstract}


\section{Introduction}
\label{sec:intro}
The global population is projected to approach 9.7 billion by 2050, while food, feed, and fibre production is expected to increase by approximately 50\% relative to 2012 levels \cite{FAO_SOLAW_2025}. At the same time, global cropland per capita declined by approximately 20\% between 2001 and 2024 \cite{FAO_Land_2026}. These trends increase the need to produce more efficiently from existing agricultural resources. Precision agriculture addresses this challenge through site-specific management of inputs such as water, nutrients, and crop treatments \cite{precision_agri_paper}. Scaling such interventions to individual plants, however, requires autonomous robots that can reliably perceive and navigate crop environments.

Autonomous agricultural robots require maps that preserve the spatial relationship between crops and traversable aisles for tasks such as row-based navigation and plant-level intervention. Geometric maps encode free space and scene structure but provide limited information about what occupies that structure \cite{slam_review}. Semantic maps add object-level context, but most systems rely on detectors or segmentation models with a fixed category set \cite{slam_review}. This couples the map to the detector's training vocabulary and creates an adaptation burden when the crop, cultivar, growth stage, or task changes.

Open-vocabulary perception offers an alternative by conditioning localisation and segmentation on natural-language prompts, allowing categories to be changed at deployment without detector retraining \cite{open_vocab_review}. Two challenges remain for agricultural mapping. First, many open-vocabulary models are computationally demanding for continuous onboard operation \cite{owl,groundingdino}. Second, specialised agricultural terms and appearances may not align reliably with the broad image--text concepts learned during large-scale pre-training \cite{open_vocab_review}. A practical agricultural mapper therefore requires both deployable open-vocabulary perception and a mechanism for obtaining a useful crop signal when direct crop prompts are unreliable.

This paper presents \textit{SANA-map}, a real-time open-vocabulary semantic mapping framework for agricultural environments. SANA-map takes an RGB-D observation and robot pose, obtains prompt-conditioned instance masks, combines the masks with depth to form a semantic point cloud, and collapses the resulting voxel representation into a multichannel metric BEV map. Each semantic channel corresponds to a category specified by the user at deployment time.

The main contribution of this paper is an open-vocabulary extension of the task-oriented mapping formulation used by Active Neural SLAM and SemExp \cite{active_neural_slam,semexp}, designed for real-time onboard deployment on a field robot and evaluated for metric crop-row reconstruction. In addition, we show that visually related proxy prompts can recover a useful crop signal when agriculture-specific prompts fail. In summary, we make four claims: (1) a frozen, prompt-conditioned open-vocabulary model can provide a usable crop signal on a commercial farm at real-time inference rates without farm- or crop-specific training; (2) the complete SANA-map pipeline sustains real-time onboard operation, although measured throughput is sensitive to map-export instrumentation; (3) SANA-map recovers metric planting-row geometry indoors against surveyed ground truth and outdoors when the pose estimate remains coherent; and (4) odometry drift propagates directly into distortion of the reconstructed row structure.

\section{Related Work}
\subsection{Open-Vocabulary Perception}
Conventional object detection and segmentation models operate over a fixed set of categories defined during training. Representative architectures such as Mask R-CNN \cite{he2017maskrcnn} and the YOLO family \cite{redmon2018yolov3,jocher2023yolov8} achieve strong performance under this formulation, but extending them to previously unseen categories generally requires additional labelled data and retraining. This constraint is undesirable for agricultural robotics, where target objects may vary across farms, crops, and deployment objectives.

Open-vocabulary perception relaxes the fixed-label assumption by aligning visual representations with natural-language concepts. ViLD \cite{gu2022openvocabularyobjectdetectionvision} demonstrated early transfer from large vision--language models, while more recent systems such as OWLv2 \cite{owl}, Grounding DINO \cite{groundingdino}, YOLO-World \cite{cheng2024yoloworld}, and YOLOE \cite{wang2025yoloerealtimeseeing} increasingly combine prompt-conditioned recognition with efficient detection or segmentation.

For robotic mapping, open-vocabulary capability alone is insufficient: inference must be fast enough for continuous onboard use and the selected prompt must produce a spatially useful signal in the target environment. SANA-map addresses this deployment gap by integrating efficient open-vocabulary perception with metric BEV mapping and by using visually related proxy prompts when direct crop-specific prompts are ineffective.

\subsection{Agricultural Perception and Mapping}
Agricultural robotics has its own perception and mapping systems, but none combine open-vocabulary prompting with persistent metric mapping. Pan et al. \cite{pan2024orchard} build an orchard visibility map from a 3-D detection network and terrain analysis, but the detector is trained on fixed orchard categories and needs retraining for new crops. Chong et al. \cite{chong2025zeroshot} segment crops and weeds with zero-shot foundation models, removing the labelling burden but without constructing a persistent map. SANA-map instead couples prompt-conditioned open-vocabulary perception with persistent BEV mapping, changing the mapped category at deployment without retraining or new segmentation labels.

\subsection{Semantic Mapping}
Classical Simultaneous Localization and Mapping (SLAM) primarily estimates robot pose while reconstructing scene geometry. Semantic mapping augments this representation with category information from detection or segmentation networks, enabling object-level reasoning in addition to localisation and collision avoidance \cite{slam_review}. Semantic geometric SLAM systems associate semantic predictions with reconstructed geometry \cite{rdsslam,dynaslam,slamantic}, while more recent NeRF- and Gaussian-splatting-based approaches provide richer dense semantic scene representations \cite{snislam,sgsslam}.

Dense 3-D reconstruction is not always required for navigation. BEV representations instead project observations into compact spatial maps that can be consumed directly by planners or learned policies. Active Neural SLAM \cite{active_neural_slam} demonstrated learned geometric mapping for navigation, and SemExp \cite{semexp} extended this formulation with semantic channels corresponding to predefined object categories.

SANA-map retains this compact multichannel BEV representation but replaces the fixed semantic vocabulary with user-defined, prompt-conditioned categories. The objective is therefore complementary to dense semantic reconstruction: a computationally efficient, reconfigurable map that preserves the metric crop-row structure required by downstream agricultural navigation and intervention tasks.

\section{SANA-map}
\label{sec:method}
\begin{figure*}[t]
    \centering
    \includegraphics[width=\textwidth]{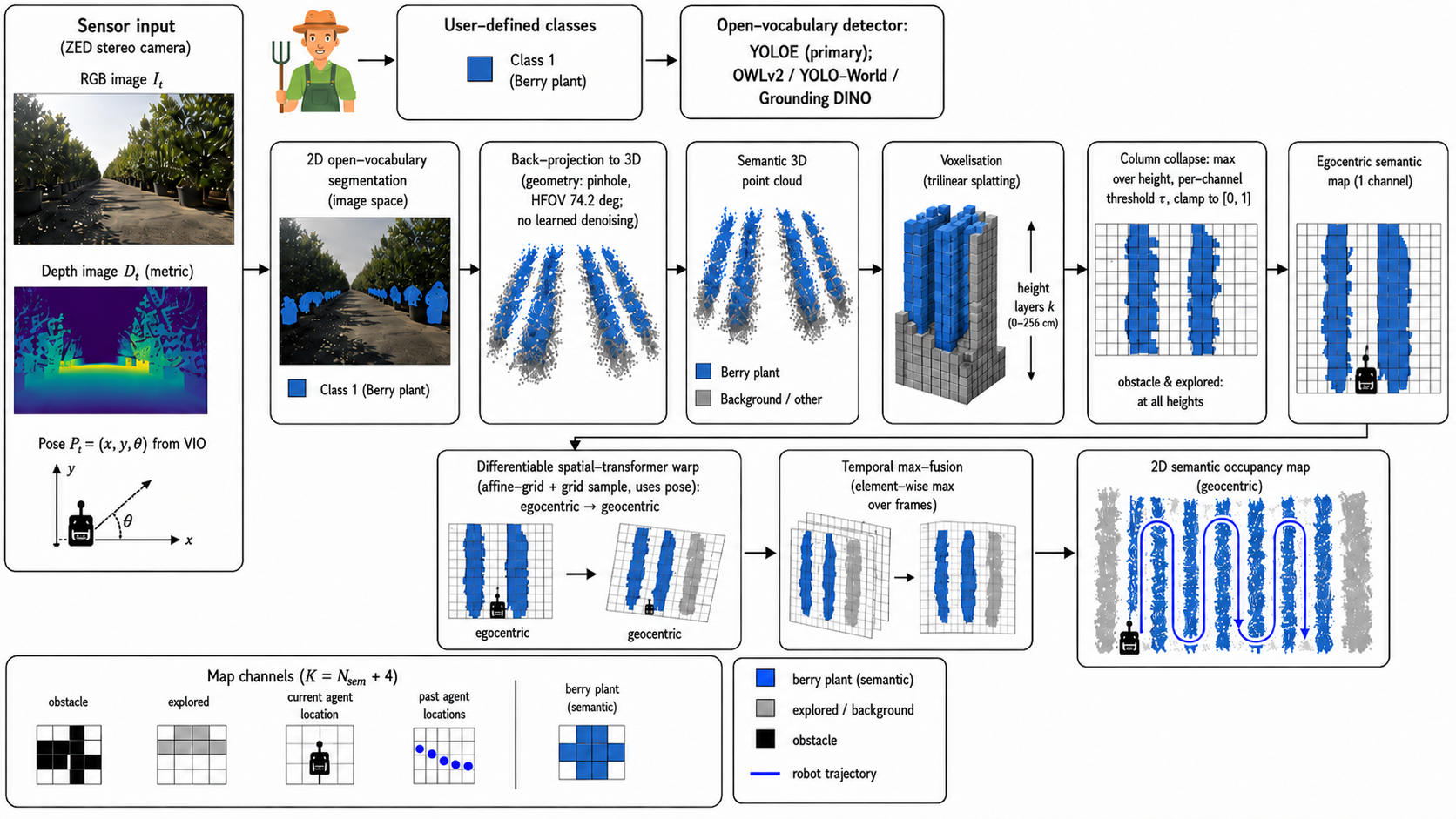}
    \caption{Overview of the SANA-map mapping pipeline. User-defined semantic
    categories condition an open-vocabulary segmentation model operating on
    RGB observations. The resulting semantic masks are combined with metric
    depth and back-projected into a 3D semantic point cloud. Voxelisation and
    vertical aggregation produce an egocentric multichannel BEV map, which is
    transformed using the estimated robot pose and temporally fused into the
    global geocentric semantic map. The four fixed map channels encode
    obstacles, explored space, current robot location, and past robot
    locations, while additional channels represent user-defined semantic
    categories.}
    \label{fig:pipeline}
\end{figure*}

SANA-map maintains a persistent metric BEV map from RGB-D observations, prompt-conditioned instance masks, and a 2-D robot pose. Figure~\ref{fig:pipeline} summarises the pipeline. The implementation is adapted from the mapping formulations of Active Neural SLAM and SemExp \cite{active_neural_slam,semexp}, with the fixed semantic channels replaced by user-defined open-vocabulary categories.

\subsection{Semantic Map Representation}
At time step $t$, SANA-map represents the environment by a map
$m_t\in[0,1]^{K\times M\times M}$ and robot pose
$\mathbf{p}_t=(x_t,y_t,\theta_t)$. Each grid cell spans $r\times r$ metres, with $r=0.05$~m in all experiments, and $K=N_{\mathrm{sem}}+4$ channels. The four fixed channels encode obstacles, explored space, current robot location, and past robot locations; the remaining $N_{\mathrm{sem}}$ channels correspond to user-specified semantic categories. We use a $25\times25$~m map ($M=500$) indoors and a $60\times60$~m map ($M=1200$) outdoors. The indoor map is initialised with the robot at its centre, while the outdoor map origin is shifted toward the row entrance to use the available extent along the direction of travel.

Unlike SemExp \cite{semexp}, whose semantic channels are tied to the fixed categories of its perception model, SANA-map creates semantic channels from text prompts supplied at deployment time. Changing the mapped category therefore does not require retraining the detector or mapper.

\subsection{Open-Vocabulary Semantic Projection}
Given an RGB image $I_t$, the open-vocabulary model produces a semantic mask tensor $S_t\in[0,1]^{H\times W\times N_{\mathrm{sem}}}$, where channel $c$ contains the mask confidence for user-defined category $c$. Section~\ref{sec:eval_perception} benchmarks four candidate detectors for onboard inference; YOLOE and YOLO-World clear the real-time threshold and both contribute to the reported mapping experiments, while OWLv2 and Grounding DINO are too slow for continuous onboard use.

The semantic masks share image coordinates with the metric depth image $D_t$. Each valid depth pixel $(u,v)$ is therefore back-projected into the camera frame using the pinhole model,
\begin{align}
    X_{u,v} &= \frac{(u-c_x)D_t(u,v)}{f}, \\
    Y_{u,v} &= D_t(u,v), \\
    Z_{u,v} &= \frac{(v-c_z)D_t(u,v)}{f},
\end{align}
where $(c_x,c_z)$ is the principal point and $f$ is the focal length. The point cloud is transformed into a gravity-aligned robot frame using the known camera mounting transform. Each 3-D point carries a feature vector $\mathbf{f}=[1,s^0,\ldots,s^{N_{\mathrm{sem}}-1}]$, where the constant term contributes to geometric occupancy and $s^c$ is the semantic confidence for category $c$.

The point cloud is discretised into a $V\times V\times K_z$ voxel grid using trilinear splatting. In the reported configuration, $V=50$ corresponds to a $2.5\times2.5$~m egocentric window indoors and $V=100$ to a $5\times5$~m window outdoors, both at 5~cm resolution. The voxel columns are then summed along the vertical axis and clamped to $[0,1]$ to form obstacle, explored, and semantic BEV channels. For the reported crop-geometry experiments, semantic evidence is accumulated over the 0.20--0.80~m height band indoors and the 0.40--0.60~m band outdoors, while explored space integrates observations over the full observed height range. A circular projection mask with retention factor $\alpha=0.4$ is used in all reported system-level experiments to reduce boundary spill from instance masks.

\subsection{Geocentric Aggregation}
The collapsed BEV channels form an egocentric map $a_t$, centred on the robot. Consecutive Visual Inertial Odometry (VIO) poses provide the relative planar motion $\Delta\mathbf{p}_t=(\Delta x_t,\Delta y_t,\Delta\theta_t)$. This motion is accumulated into the map pose and used to warp $a_t$ into the geocentric frame with an affine spatial transform. The warped observation $\tilde{a}_t$ is fused with the persistent map by an element-wise maximum,
\begin{equation}
    m_t[c,i,j]=\max\!\left(m_{t-1}[c,i,j],\tilde{a}_t[c,i,j]\right),
    \label{eq:temporal_max}
\end{equation}
so previously observed obstacles and semantic evidence persist in the global representation. SANA-map updates the global map every 30 frames in the deployed configuration. Each update immediately triggers a map export that saves the current global map as a PNG image for visualisation, debugging, and iterative testing; Section~\ref{sec:eval_runtime} isolates this export's I/O cost from the mapping computation itself. Because the geocentric placement depends directly on the supplied pose, accumulated VIO error also accumulates in the reconstructed map; this dependence is evaluated explicitly in Section~\ref{sec:eval_drift}.

\section{Experimental Evaluation}
\label{sec:eval}
The evaluation is structured around the four claims stated in Section~\ref{sec:intro}. We first assess open-vocabulary crop perception, then end-to-end onboard throughput, metric row-geometry reconstruction, and finally sensitivity to pose drift.

\subsubsection*{Experimental Setup}
Experiments are conducted on a Clearpath Husky A300 equipped with a Stereolabs ZED~2i stereo camera operating at $1280\times720$ resolution and 30~Hz. The ZED provides the RGB image, metric depth, and VIO pose used by SANA-map. A Hesai XT32 Light Detection and Ranging (LIDAR) is recorded for offline evaluation only and does not contribute to the mapping pipeline. Onboard computation is provided by an Intel i7-13700TE CPU, an NVIDIA RTX~4060 GPU with 8~GB of memory, and 32~GB of RAM. Camera intrinsics for the back-projection in Section~\ref{sec:method} follow the pinhole model, computed from the ZED's reported horizontal field of view ($100.39^{\circ}$) at the deployed $1280\times720$ capture resolution. The reported mapping experiments run YOLOE and YOLO-World at confidence 0.2 and IoU 0.5. The throughput benchmark in Section~\ref{sec:eval_perception} instead uses confidence 0.1 for YOLOE and YOLO-World and confidence 0.2 for OWLv2 and Grounding DINO, with IoU 0.5 throughout.

\begin{figure*}[t]
    \centering
    \includegraphics[width=0.49\textwidth]{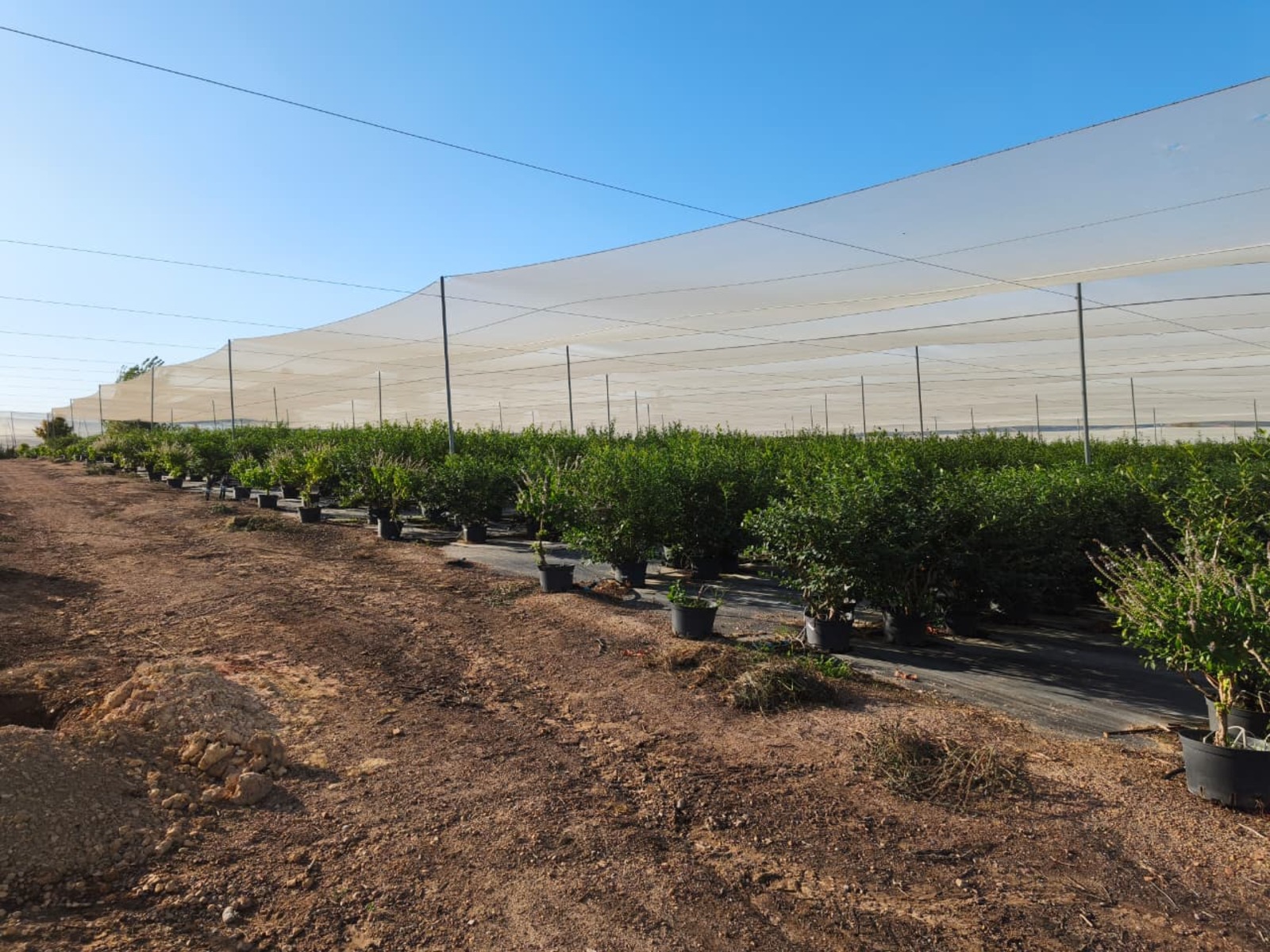}\hfill
    \includegraphics[width=0.49\textwidth]{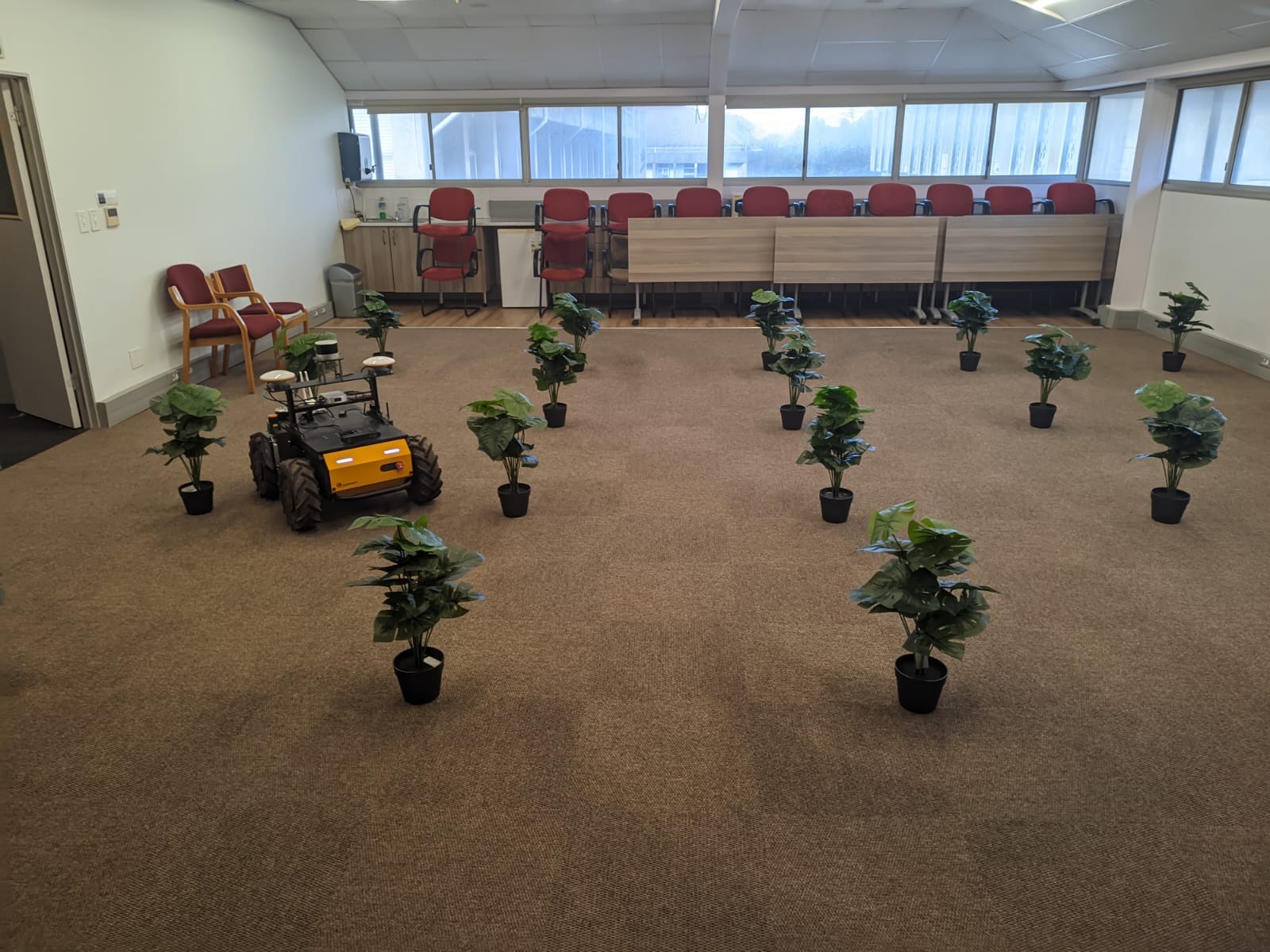}
    \caption{Experimental platform and test environments. Left: commercial berry-farm rows at Greendale Berry Farm. Right: the Husky A300 sensor platform in the controlled $4\times5$ indoor plant grid.}
    \label{fig:test_sites}
\end{figure*}

Controlled indoor experiments use 20 artificial plants arranged in a $4\times5$ grid with 1.5~m spacing between adjacent plants. Outdoor experiments are conducted at Greendale Berry Farm in Klapmuts, Paarl, Western Cape. Figure~\ref{fig:test_sites} shows the platform and test environments.

\subsubsection*{Evaluation Metrics}
The indoor grid is surveyed independently of all onboard sensors and provides metric ground truth. Plant instances are extracted from the semantic map using connected components and grouped into rows to estimate inter-row and inter-plant spacing.

No survey is available outdoors, so we construct a category-aware proxy reference. We accumulate LIDAR sweeps using offline LIDAR odometry, crop them to 0.20--0.40~m above ground where neighbouring plants remain separable, and manually annotate them in CVAT, one shape per plant. We use circles rather than boxes outdoors, since a berry bush has no meaningful axis-aligned extent. We align camera and LIDAR maps using their driven trajectories rather than semantic instances. On a regular planting grid, matching individual plants lets the registration lock onto the wrong row, producing implausible 3--7~m translations. The driven path's asymmetric shape avoids this and fixes the alignment uniquely. We fit a rigid transform by default and additionally fit a similarity transform, one uniform scale, when the two disagree materially. On the 16~April Run~1 traverse the residual halves from 0.50 to 0.36~m at a recovered scale of 1.028, isolating the odometry-scale error from the non-systematic residual. Applying the same reference construction indoors reproduces the surveyed inter-plant spacing with 0.056~m RMSE, providing an estimate of reference uncertainty.

We recover plant instances by thresholding the semantic channel at confidence $\geq 0.30$ and retaining connected components above a minimum area of 0.05~m\textsuperscript{2} indoors and 0.01~m\textsuperscript{2} outdoors, chosen from the bimodal gap between projection speckle and true plant blobs. We match each detected instance to its nearest reference plant within a radius of 0.75~m indoors and 0.45~m outdoors, kept below half the surveyed plant spacing so a plant cannot match its neighbour. For matched plant centres we report precision, recall, and F1 score. For estimated row spacings $d_j$ and reference spacings $d_j^{\star}$, we report
\begin{equation}
    \mathrm{MAE}_d=\frac{1}{J}\sum_{j=1}^{J}\left|d_j-d_j^{\star}\right|.
    \label{eq:mae_d}
\end{equation}

\subsection{Open-Vocabulary Crop Perception}
\label{sec:eval_perception}
In the first experiment, we evaluate whether frozen, prompt-conditioned open-vocabulary perception can provide a usable crop signal without farm- or crop-specific detector training.

On the target hardware, YOLOE and YOLO-World achieve 30.3 and 27.2~fps, respectively, while OWLv2 reaches 3.0~fps and Grounding DINO 0.84~fps; only YOLOE and YOLO-World clear the real-time threshold, so the remaining mapping experiments use these two. Prompt choice is equally important in the outdoor scene. With YOLOE, the direct prompts ``plant'' and ``blueberry bush'' produce no detections, while ``bush'' produces 0.22 detections per frame. In contrast, the proxy prompts ``potted plant'' and ``flower pot'', which describe the visible plant containers, produce 3.44 and 2.27 detections per frame, respectively. A similar ordering is observed with YOLO-World, and the outdoor field deployment reported below uses YOLOE.

\begin{figure}[t]
    \centering
    \includegraphics[width=\linewidth]{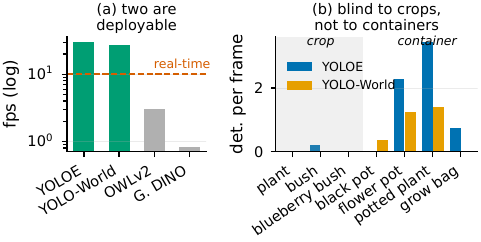}
    \caption{Open-vocabulary perception on the target platform: (a) detector throughput on target hardware, and (b) detection yield per frame for direct crop prompts compared with the successful proxy prompts.}
    \label{fig:perception}
\end{figure}

Indoors, the deployed configuration achieves mean recall of 0.977, precision of 0.866, and F1 score of 0.917, pooled over 15 runs (five repeats each of YOLOE-11, YOLOE-26, and YOLO-World); 12 of the 15 runs recover all 20 plants. Figure~\ref{fig:perception} combines the model-throughput comparison with the per-prompt detection yield for crop and proxy prompts. These results support the first claim: frozen open-vocabulary perception can provide a useful agricultural mapping signal at real-time inference rates, but the usefulness of that signal depends strongly on prompt choice.

\subsection{Real-Time Onboard Performance}
\label{sec:eval_runtime}
In the second experiment, we evaluate whether the complete SANA-map pipeline sustains real-time operation on onboard compute and quantify the effect of map-export instrumentation on measured throughput.

Across 121 indoor runs comprising 132,475 frames, the median end-to-end frame time is 73.0~ms (13.7~Hz), with 99.1\% of frames completing within 100~ms. Across five outdoor traverses comprising 46,015 frames, the median frame time is 47.9~ms (20.9~Hz), with 95.9\% of frames below 100~ms. The semantic-mapping stage remains comparable between sites at 10.6~ms indoors and 13.4~ms outdoors, ruling out mapping computation as the source of the indoor-outdoor gap in end-to-end frame time. The indoor campaign instead exports the map on every frame rather than every 30th frame, to support the per-run connected-component comparison against survey ground truth in Section~\ref{sec:eval_geometry}; this additional per-frame export I/O accounts for the remaining gap, consistent with the controlled export-frequency comparison below.

A controlled outdoor pair isolates the effect of map-export frequency, holding the 30-frame update cadence fixed and varying only how often SANA-map saves the resulting map to disk for visualisation and debugging. The deployed configuration exports once per update, every 30th frame; forcing a save on every incoming frame instead reduces throughput to 6.5~Hz, whereas the every-30th-frame default sustains 22.4~Hz, a $3.43\times$ increase. Semantic-mapping time changes only from 14.76 to 13.47~ms, showing that the large throughput difference comes from export I/O rather than the mapping computation itself. Table~\ref{tab:runtime} summarises the result and supports the second claim that SANA-map operates at real-time rates on onboard compute while measured end-to-end throughput can be strongly affected by map-export I/O.

\begin{table}[t]
    \centering
    \caption{End-to-end runtime and controlled map-export comparison.}
    \label{tab:runtime}
    \small
    \begin{tabular}{lccc}
        \toprule
        Setting & Frame (ms) & Rate (Hz) & Mapping (ms) \\
        \midrule
        Indoor campaign & 73.0 & 13.7 & 10.6 \\
        Outdoor campaign & 47.9 & 20.9 & 13.4 \\
        Export every frame & 152.8 & 6.5 & 14.76 \\
        Export every 30th & 44.6 & 22.4 & 13.47 \\
        \bottomrule
    \end{tabular}
\end{table}

\subsection{Metric Row-Geometry Reconstruction}
\label{sec:eval_geometry}
In the third experiment, we evaluate whether SANA-map recovers the metric geometry of planting rows.

\textbf{Indoor.} With the deployed configuration, SANA-map recovers the correct four-row structure in 12 of 15 runs. All three failures occur with YOLOE-11 and over-segment the field, 22, 22, and 26 detected instances against 20 true plants; the resulting spurious instances break the row-clustering step entirely rather than producing a shifted or fragmented geometry estimate. This failure mode is distinct from the incomplete-recall runs in Section~\ref{sec:eval_perception}: over-detection, not missed plants, breaks row assignment here. Conditioned on successful row recovery, the mean reconstructed inter-row spacing is 1.541~m against the surveyed 1.500~m spacing, a 0.041~m bias in the mean. The per-measurement $\mathrm{MAE}_d$ (Equation~\ref{eq:mae_d}) is larger, at 0.062~m (std 0.067~m across the 36 measured gaps, RMSE 0.078~m), because individual row-to-row gaps fall on both sides of the surveyed spacing rather than sharing a uniform offset. This is close to one cell at the 5~cm map resolution. Inter-plant spacing is less stable, with $\mathrm{MAE}_d=0.205$~m, primarily because a single plant can fragment into multiple connected components along the row direction.

\textbf{Outdoor.} The Greendale site is organised into paired beds, with two closely spaced rows separated by larger bed-to-bed gaps. On the 15 April session, three of five YOLOE traverses recover a stable row structure. Their estimated within-bed spacings are 2.604, 2.488, and 2.752~m against a proxy-reference spacing of 2.481~m, yielding $\mathrm{MAE}_d=0.134$~m. The remaining two traverses contain too few mapped instances for a stable row estimate and are treated as semantic-coverage failures rather than geometry estimates.

\begin{figure}[t]
    \centering
    \includegraphics[width=\linewidth]{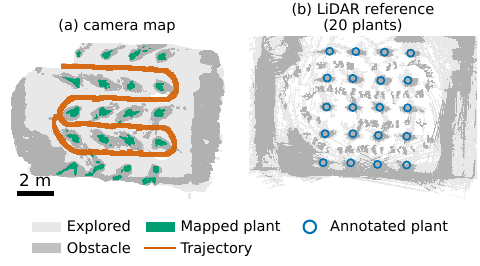}\\[3pt]
    \includegraphics[width=\linewidth]{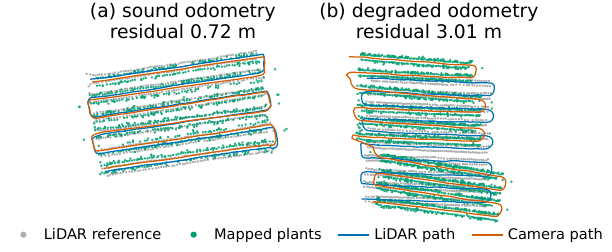}
    \caption{Metric row-geometry reconstruction. Top: indoor SANA-map against the surveyed/LIDAR reference. Bottom: a representative coherent outdoor reconstruction against the annotated proxy reference.}
    \label{fig:geometry}
\end{figure}

Figure~\ref{fig:geometry} shows representative indoor and outdoor reconstructions against their references. Together, these results support the third claim that SANA-map recovers planting-row geometry in metric units when sufficient semantic coverage and a coherent pose estimate are available.

\subsection{Sensitivity to Pose Drift}
\label{sec:eval_drift}
In the fourth experiment, we evaluate how pose-estimation quality affects the geometric consistency of the semantic map.

Two outdoor traverses recorded on 16 April with the same mapping configuration exhibit markedly different pose behaviour. Run~1 covers 419~m and accumulates drift equivalent to 0.29\% of travelled distance, whereas Run~2 covers 686~m and accumulates 3.07\%, approximately an order of magnitude more. Run~2 has already accumulated 8.6~m of error after 100~m, so the degradation cannot be explained solely by its longer traverse.

\begin{figure}[t]
    \centering
    \includegraphics[width=\linewidth]{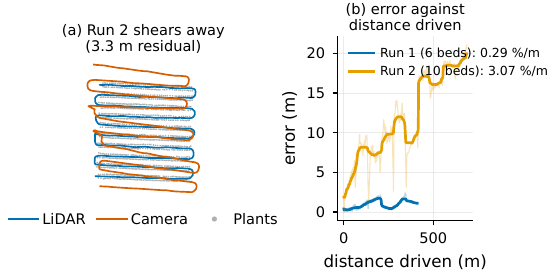}
    \caption{Effect of pose drift on SANA-map: a coherent traverse compared with the drift-degraded traverse, showing trajectory divergence and the corresponding distortion of reconstructed crop rows.}
    \label{fig:drift}
\end{figure}

After rigid trajectory alignment, the Run~2 camera trajectory progressively shears away from the LIDAR reference, and the reconstructed rows exhibit the same distortion. Run~1 retains coherent row structure, whereas Run~2 recovers only 9--14 rows against a 20-row reference, depending on the map configuration. Across passes, the camera-derived row orientation varies by $6.00^\circ$, compared with $0.74^\circ$ for the LIDAR-derived reference. Figure~\ref{fig:drift} visualises this propagation from trajectory drift to map distortion. These results support the fourth claim that pose quality bounds global map consistency.

\section{Discussion and Limitations}
\label{sec:discussion}
The experiments show that open-vocabulary perception can be integrated into a compact BEV mapping pipeline and deployed onboard an agricultural robot without farm- or crop-specific detector training. The field results also show that deployment-time flexibility depends on more than choosing an open-vocabulary model: the prompt must correspond to a visual concept that the model can reliably localise. At Greendale, direct agricultural prompts produced little useful signal, whereas visually related proxy prompts recovered the crop structure with the same frozen model. Once projected into the map, this signal was sufficient to recover the dominant row geometry, with 0.062~m inter-row MAE indoors and 0.134~m within-bed MAE on successful outdoor traversals. The runtime results further show that instrumentation can substantially alter the measured end-to-end rate even when the semantic-mapping computation is unchanged.

The evaluation has four principal limitations. First, outdoor geometry is measured against a manually annotated LIDAR-derived proxy reference rather than surveyed ground truth and therefore inherits LIDAR-odometry and annotation uncertainty. Second, the field evaluation is limited to one commercial berry farm, so the effectiveness of proxy prompting across other crops, cultivation systems, and visual conditions remains untested. Third, SANA-map inherits error from its pose source: locally correct semantic observations can produce a globally distorted map when VIO drifts, and the present system does not perform loop closure or global trajectory optimisation. Finally, connected-component extraction can fragment individual plants, making plant-level spacing less reliable than row-level geometry. The evaluation also has no direct baseline: a fixed-vocabulary detector fine-tuned on Greendale imagery, or a LIDAR-only row-mapping pipeline, would quantify what open-vocabulary flexibility costs relative to a crop-specific or geometry-only alternative. We leave this comparison to future work. These limitations bound the claims of this work to real-time semantic mapping and row-geometry recovery under sufficiently coherent pose estimation; they do not establish crop-independent prompt robustness or globally consistent SLAM.

\section{Conclusion}
\label{sec:conclusion}
This paper presented SANA-map, a real-time open-vocabulary semantic mapping system for agricultural environments. SANA-map combines prompt-conditioned instance segmentation with RGB-D projection to construct a multichannel metric BEV map whose semantic categories can be specified at deployment without detector retraining. Experiments on a controlled indoor test bed and a commercial berry farm demonstrate that efficient open-vocabulary perception can provide a useful agricultural semantic signal when paired with appropriate prompts, while the complete system operates at real-time rates on onboard compute. Conditioned on successful row recovery (12 of 15 indoor runs, 3 of 5 outdoor traverses), the resulting maps recover inter-row geometry with 0.062~m MAE indoors and within-bed geometry with 0.134~m MAE outdoors. A controlled instrumentation experiment further shows that per-frame map export can reduce throughput from 22.4 to 6.5~Hz, and a separate drift analysis demonstrates that global map geometry remains bounded by pose quality. SANA-map therefore provides a practical, reconfigurable semantic map built through visually grounded proxy prompting; evaluating its benefit for downstream tasks such as row-based navigation and plant-level intervention is future work.

\section*{Acknowledgments}
This work is based on research supported in part by the National Research Foundation of South Africa (NRF) (Ref. No. PMDS250516313321). This work also received funding from the Google.Org AI Collaborative on Food Security. The funder was not involved in the study design, collection, analysis, interpretation of data, the writing of this article, or the decision to submit it for publication.

The opinions, findings, conclusions, or recommendations expressed in this work are those of the authors alone, and the NRF accepts no liability whatsoever in this regard.

\bibliographystyle{IEEEtran}
\bibliography{ref}

\end{document}